# A Multimodal Approach to Detect Driver Drowsiness

Mayur S. Gowda
Dept. of Electrical and Computer Engineering
Carnegie Mellon University
Pittsburgh, USA
mayursri@andrew.cmu.edu

Viswanath Talasila
Dept. of Electronics and TeleCommunication Engg.
Ramaiah Institute of Technology
Bangalore, India
viswanath.talasila@msrit.edu

S A Raafay Umar
Centre for Imaging Technologies
Ramaiah Institute of Technology
Bangalore, India
raafay25@gmail.com

Rashmi Alva
Center for Imaging Technologies
Ramaiah Institute of Technology
Bangalore, India
rashmi.alva@msrit.edu

***Abstract*—Driver fatigue, manifesting as drowsiness and loss of concentration, poses a significant risk to road safety. We present a novel real-time approach for detecting driver fatigue by combining feature recognition, head pose estimation, and eye gaze tracking. Utilizing 3D landmarks from the MediaPipe framework, our method provides a comprehensive assessment of driver alertness in both real-world and controlled environments. Our system leverages the YOLOv5 algorithm for feature recognition to extract crucial driver cues and employs advanced 3D facial landmarks from MediaPipe for precise head and eye position estimation. This multimodal approach effectively evaluates driver concentration and alertness, focusing on critical fatigue indicators such as drowsiness and yawning. The face mesh, with 468 facial landmarks, calculates head position, eye position, and blink patterns to accurately identify signs of sleepiness. A total of 17 subjects participated in the data collection, driving the car under various lighting conditions and 13 subjects for in lab data collection under different lighting conditions. This diverse dataset was instrumental in training and testing the model, ensuring its robustness and adaptability to real-world scenarios. By integrating these techniques, our approach offers robust detection of driver fatigue and concentration levels, enhancing road safety.**

## I. INTRODUCTION

Driver Monitoring Systems (DMS) are increasingly essential for improving road safety by continuously observing driver behavior and attention. These systems use cameras and sensors to monitor facial expressions, eye movements, and head positioning in real-time, allowing for the detection of fatigue, or distraction. They can identify behaviors such as using a phone while driving and provide alerts to refocus attention on the road. Advanced DMS can also detect signs of drug or alcohol impairment, preventing the vehicle from starting if the driver is found to be intoxicated. These technologies are particularly important in semi-autonomous and autonomous vehicles, ensuring a smooth transition between manual and automated driving modes while prioritizing driver safety.

Beyond improving safety, DMS collect valuable data on driver behavior, offering insights that can be used to enhance traffic safety and driver education. However, privacy concerns related to the collection and storage of personal data must be addressed for widespread adoption.

Many attention-monitoring systems have been developed to prevent highway accidents by identifying driving patterns such as speed, steering, lane-keeping, acceleration, braking, and gear changes [1]. Driver behavior analysis can be performed through visual or physiological feature-based methods. Visual methods track the driver’s head, eye, torso, arm, and leg movements [2], while physiological methods measure brain activity, heart rate, and pulse rate [3]. The choice between these methods depends on factors such as vehicle type and individual driving behaviors. Physiological methods, though accurate, are intrusive because they require physical connections between the driver and monitoring equipment. Visual methods are less obtrusive and have gained popularity recently. This study emphasizes the use of visual feature-based methods for monitoring driver attention.

Extensive research has been conducted on visual feature-based detection of driver attention, focusing on identifying drowsiness and distraction. Drowsiness detection systems use cues like eyelid movement, facial expressions, yawning, and nodding to identify fatigue. This study highlights facial feature recognition [17] and classification using object detection, eye gaze tracking, and head pose estimation in both real-time traffic and laboratory conditions. We analyze various factors affecting feature detection.

Our primary objective is to provide a solution for driver behavior classification by integrating multiple algorithms in different lighting conditions and reducing false positive alerts for distraction and drowsiness. Integration of the magnetometer and GPS [19] with the classification model would also help in reducing the false positives by accurately distinguishing between intentional head movements and genuine distractions, enhancing the system's reliability.

In this paper, we employ computer vision techniques to assess whether a driver is focused, sleepy, or distracted. Feature detection is carried out using YOLOv5 [4], YOLOv5 is trained on over 250,000 images, classified into categories such as focused, sleepy, and distracted. Head pose estimation determines head orientation, while eye gaze tracking identifies eye position and direction. Combining these algorithms enhances the robustness of feature classification.

This paper is organized as follows: Section 2 reviews the work conducted in the field of driver monitoring system. Section 3 covers dataset collection and preparation. Section 4 describes the methodologies used for driver monitoring, detailing the object detection, eye gaze estimation, and head pose estimation algorithms, and their integration. Section 5 presents the results obtained for individual and combined algorithms under different lighting conditions in both real-time and lab settings. Section 6 discusses the conclusion and future scope of this research.

## II. LITERATURE SURVEY

In the rapidly evolving field of transportation, autonomous vehicles are revolutionizing how we think about mobility, and Driver Monitoring Systems (DMS) are crucial in this transformation. DMS provide detailed insights into both driver and passenger conditions using advanced computer vision techniques. This literature survey reviews various methodologies for DMS, highlighting their strengths and weaknesses, and shows how our approach overcomes existing challenges. Object detection is fundamental to computer vision and is vital for identifying objects in images or videos. It has broad applications, including autonomous driving, surveillance, and augmented reality. Key frameworks like Faster R-CNN, YOLO (You Only Look Once), SSD (Single Shot Detector) [5], and Mask R-CNN offer unique advantages, balancing accuracy and speed to meet the diverse demands of real-world applications. Object detection algorithms are categorized into anchor-based, anchor-free, and transformer-based detectors [6]. Using anchor-based object detection, we can accurately identify facial features essential for DMS analysis.

MediaPipe [7, 8] is a versatile framework for detecting faces and facial landmarks using deep learning models. It excels even under varying lighting or orientation conditions, making it valuable for real-time video analysis and facial recognition. MediaPipe provides 468 keypoints to predict face direction through yaw, roll, and pitch angles [9]. For head pose estimation, Deep Set architectures process images through a Convolutional Neural Network (CNN), producing fixed-size feature vectors handled by a permutation-invariant Deep-Set architecture [10]. An alternative is using a Siamese network [11] on 3D point clouds to regulate pose angle regression. Linear regression [12] can also train images captured from various poses. Eye gaze tracking is crucial for determining driver attention, with techniques categorized into feature-based, model-based, cross-ratio-based, and appearance-based methods [13]. Feature-based methods [14, 15] leverage eye features, model-based methods [16] use facial models, cross-ratio-based methods employ infrared reflections, and appearance-based methods use machine learning on eye images.

Detecting driver drowsiness through facial feature recognition, eye gaze estimation, and head pose estimation is essential for road safety. Technologies that monitor facial features, gaze patterns, and head pose can alert drivers or activate vehicle safety systems. A survey by [17] explored various techniques for detecting and mitigating driver distractions, highlighting sensor-based systems like eye tracking and facial recognition, often analyzed using machine learning algorithms. Intelligent Driver Assistant Systems (IDAS) [18] leverage IoT and computer vision to analyze live video streams, detecting lane departures, pedestrians, and traffic signs. Methods like Viola Jones, DLib, Yolo V3, and CNN architecture, and SVM are used for facial expression detection. Drowsiness detection can also involve speed recordings, EEG signal analysis, or advanced target detection using YOLOv5 with BiFPN. While each method has pros and cons, our methodology provides a cost-effective solution with less computational demand. By using YOLOv5 and MediaPipe, we perform facial feature recognition, head pose estimation, and eye gaze tracking to assess driver attentiveness.

## III. DATASET PREPARATION

Figure 1 illustrates the strategic camera placements inside the car. During the data collection phase, considerable attention was paid to optimizing camera positioning to capture high-quality, diverse datasets from various angles. The experiment utilized two cameras: the Intel RealSense Depth Camera D435i and the GoPro Hero 2018. The GoPro Hero was clipped onto the sun visor, while the Intel RealSense camera was mounted above the steering wheel. Although the Intel RealSense Depth Camera D435i supports both RGB and depth sensing, we used only the RGB functionality for this study. This allowed us to focus on capturing color-based visual cues, such as facial expressions, head movements, and other key features of the driver. By gathering data from different camera positions and types, the model's ability to accurately predict the driver's facial characteristics across various conditions was strengthened. Both cameras contributed data for training the model, while the Intel camera's data was used exclusively for testing.

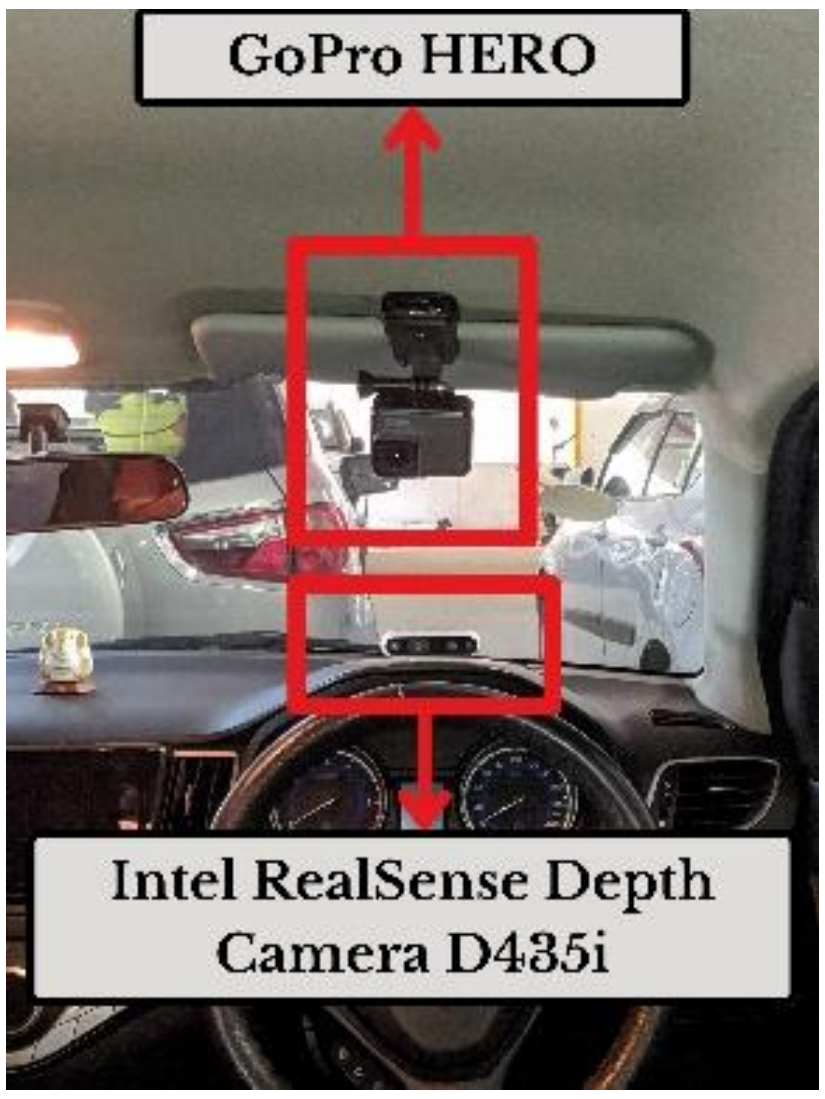

Fig. 1. Placement of different Camera’s in the car for data collection

## IV. METHODOLOGY

### *A. Feature Detection*

Face detection with YOLOv5 in Python involves recognizing and locating specific features within images or video frames. The process starts with building a dataset, which includes annotated images or videos indicating where the target features or objects are located. In our study, we collected data from 17 drivers in Bangalore, manually annotating approximately 114,000 images and around 99,000 images annotated from lab condition as well, for training two different YOLOv5 models. Using frameworks like PyTorch, the YOLOv5 model is trained to identify these features based on the annotations, optimizing its parameters for better accuracy. Once trained, the model can detect features in new images or video frames, providing bounding boxes and class probabilities for precise identification.

The data configuration file is essential for setting up the custom dataset's parameters. In our project, the dataset is designed to detect states such as "Focused," "Distracted," and "Sleepy," with the number of classes set to 3. Among the different YOLOv5 models, we chose the YOLOv5l model to handle our dataset of 114,000 images at 640×640 pixels each. During training, we configured parameters like batch size, number of epochs, and image size. The batch size was set to 192, and the image size to 640, also we have used 4 Tesla V100 GPUs for the training purpose. Training the model for 100 epochs was determined to be optimal, as we noticed consistent improvement in accuracy until it stabilized, with further epochs yielding no significant performance gains.

## *B. Head Pose Estimation*

Head pose estimation using Python Mediapipe is a method used to determine the orientation of a person's head in three-dimensional space. Mediapipe [7] combines machine learning and computer vision techniques to identify facial landmarks, such as the eyes, nose, and mouth, and then calculates the head's rotational angles relative to a fixed coordinate system. This allows applications to track and interpret head position, tilt, and rotation, which can be useful in areas like virtual reality, facial animation, and human-computer interaction. In our algorithm, head pose estimation analyzes the driver's head position and categorizes it into four classes: "Looking Left," "Looking Right," "Forward," "Looking Up," or "Looking Down."

## *C. Eye-Gaze Estimation*

The eye gaze tracking algorithm uses facial landmark detection to locate eye positions and calculate blink ratios. This algorithm processes a stream of input frames from a camera and includes essential functions for extracting and analyzing the eye regions. Initially, it detects key facial points to accurately pinpoint the eye areas within each frame. The normalized landmark coordinates are then converted to pixel values to precisely identify the eye regions.

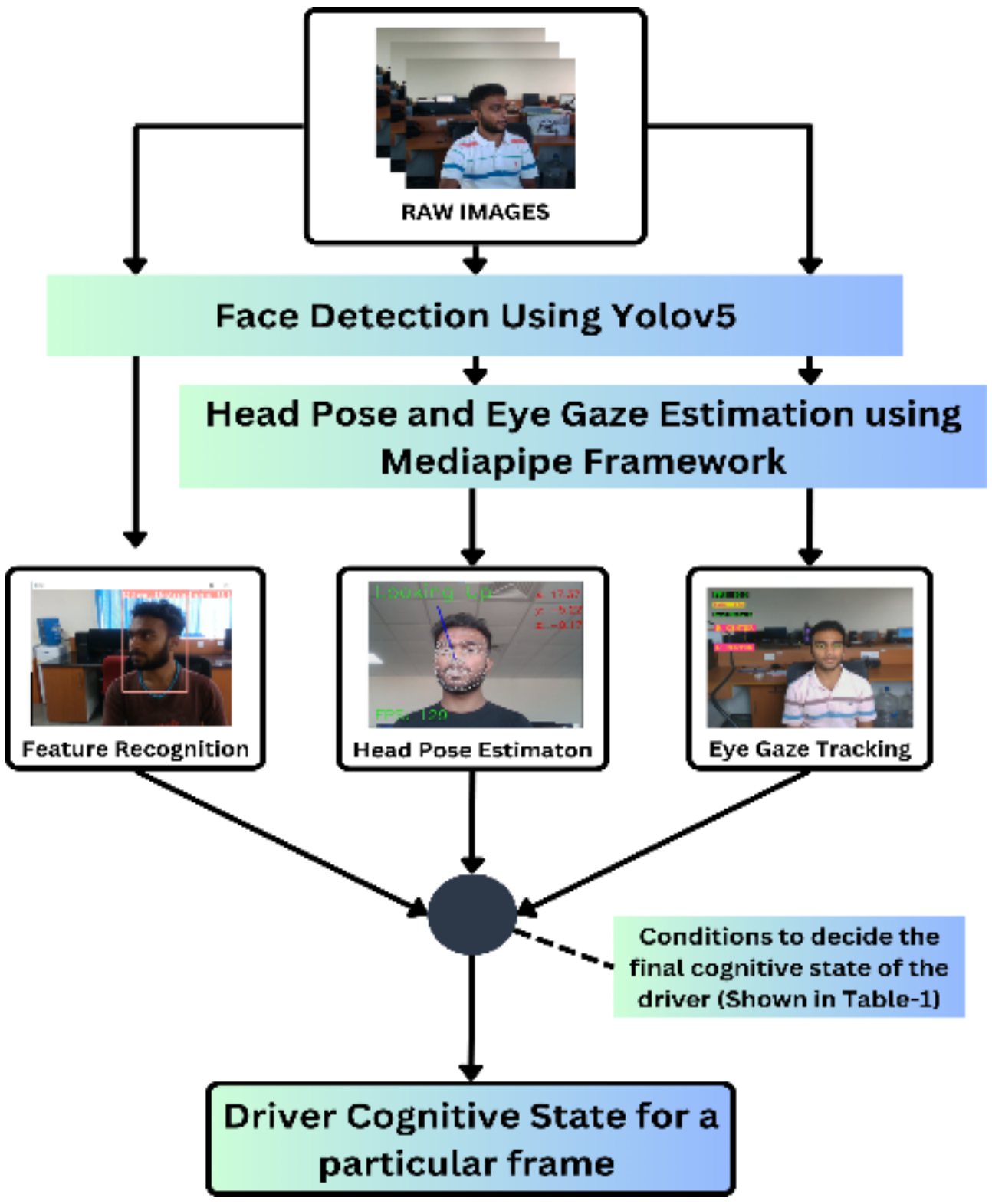

Fig. 2. Block Diagram of the overall system used for Cognitive state detection.

After identifying the eye regions, the algorithm separates the left and right eyes from the input frames using a custom mask to differentiate the eye regions from other facial areas. This results in cropped eye images ready for further processing.

To determine the eye position, the algorithm applies blurring to enhance the cropped images and reduce noise. It then uses a thresholding technique to convert the images into binary form, distinguishing between dark and light pixel areas. The binary image is divided into three sections: right, center, and left. The algorithm counts the number of dark (black) and light (white) pixels in each section to determine the eye gaze direction, with more dark pixels in a particular section indicating the presence of the iris in that area. This analysis reveals whether the eye is directed towards the left, right, or center.

Calculating the blink ratio is a key part of analyzing eye gaze. The algorithm measures the distances between pairs of facial landmarks that represent the eye's horizontal and vertical outlines. These distances show how much the eyes are open or closed, helping to calculate the blink ratio. By combining the blink ratios from both eyes, the algorithm provides an overall blink ratio for each frame, which serves as a reliable measure of eye openness and can be used to assess a person’s focus and engagement levels. The overall system flow for the cognitive state detection is shown in Figure 2. And, Table-1 shows the conditions that is used for deciding the final cognitive state of a driver based on the combined modules.

TABLE I. HEURISTICS USED TO COMBINE THE THREE STAGES AND ASSIGN A CLASS FOR EACH FRAME

| Modules Combined | Explanation |
| --- | --- |
| **Feature Detection (FD) + Head Pose (HP)** | **Focused**: Classify as "Focused" if:<br>HP $\in$ {Forward, Looking Right, Looking Left} $\wedge$ FD = "Focused"<br>**Distracted**: Classify as "Distracted" if:<br>HP $\in$ {Forward, Looking Right, Looking Left, Looking Up, Looking Down} $\wedge$ FD = " Distracted "<br>If HP is either of the case and the FD is Distracted<br>**Sleepy**: Classify as "Sleepy" if FD = "Sleepy" |
| **Feature Detection (FD) + Eye Gaze (EG)** | **Focused**: Classify as "Focused" if:<br>Eye Position $\in$ {"Center", "Left", "Right") $\wedge$ FD = "Focused"<br>**Distracted**: Classify as “Distracted” if either of the following conditions is met:<br>1) Eye Position $\in$ ("Center", "Left", "Right") $\wedge$ FD = " Distracted "<br>2) Eye Position $\in$ ("Right", "Left") $\wedge$ FD = "Focused"<br>**Sleepy**: Classify as "Sleepy" if FD = "Sleepy" $\wedge$ Blink Detected.<br>(This may not be robust because of the blinks used to categorize the sleepiness. But, for this purpose we have introduced the statistical analysis method which reduces the false positive indications) |
| **Head Pose (HP) + Eye Gaze (EG)** | **Focused**: Classify as "Focused" if:<br>(HP $\in$ {Forward, Looking Up}) $\wedge$ (Eye Position $\in$ {"Center", "Left", "Right")<br>**Distracted**: Classify as " Distracted " if:<br>(HP $\in$ {Looking Left, Looking Right, Looking Down, Looking Up}) $\wedge$ (Eye Position $\in$ {"Left", "Right"})<br>**Sleepy**: Classify as "Sleepy" if Blink Detected<br>(For this case we perform Statistical Analysis) |
| **Feature Detection (FD) + Head Pose (HP) + Eye Gaze (EG)** | **Focused**: Classify as "Focused" if:<br>FD = "Focused" $\wedge$ (HP $\in$ {Forward, Looking Up}) $\wedge$ (Eye Position $\in$ {"Center", "Left", "Right"})<br>**Distracted**: Classify as " Distracted " if:<br>FD = " Distracted " $\wedge$ (HP $\in$ {Looking Right, Looking Left, Looking Up, Looking Down}) $\wedge$ (Eye Position $\in$ {"Right", "Left"})<br>**Sleepy**: Classify as "Sleepy" if FD = "Sleepy" $\wedge$ Blink Detected<br>(We perform statistical analysis) |

# V. RESULTS

## *A. Individual module results (Comparison between the lab and car environment data):*

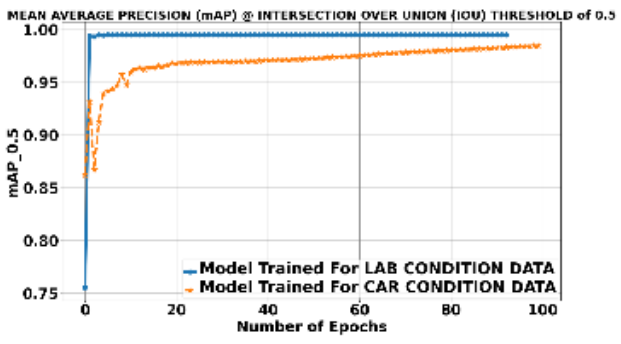

Fig. 3. mAP @ IoU of 0.5

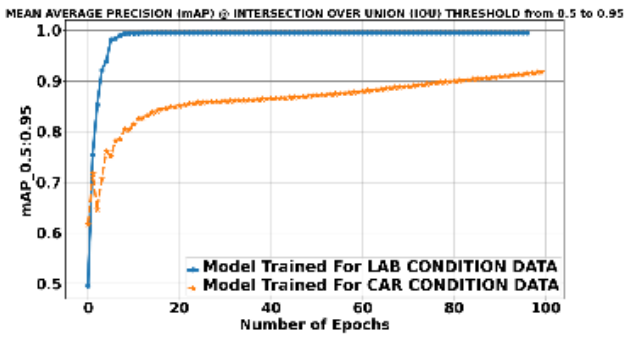

Fig. 4. mAP @ IoU of 0.5:0.95

$$\text{Precision (P)} = \frac{\text{True Positives}}{(\text{True Positives} + \text{False Positives})} \quad (1)$$

$$\text{Recall (R)} = \frac{\text{True Positives}}{(\text{True Positives} + \text{False Negatives})} \quad (2)$$

$$\text{F1} = 2 * (\text{P} * \text{R}) / (\text{P} + \text{R}) \quad (3)$$

Figure 3. shows the mAP @ IoU of 0.5 obtained for object detection for both lab and Car condition (Actual Driving in the city condition) dataset. (IoU: Intersection over Union with a threshold value of 0.5 means prediction with detection rate greater than 0.5 is classified as True Positive whereas detection rate lesser than 0.5 is classified as False Positive). The evaluation of Model trained for Lab Condition data (Model-1) reveals a satisfactory performance trajectory. Starting with a mAP of 0.75524, the model rapidly converges to a mAP consistently above 0.99 within the initial training epochs. This indicates the Model-1's accuracy in detecting faces in controlled lab conditions.

Conversely, Model trained for car condition data (Model-2) exhibits a slightly higher initial mAP of 0.86245, indicative of its capability to handle the challenges posed by car conditions. Over the training process, Model-2 gradually approaches the performance of Model-1, consistently achieving mAP values above 0.93. This highlights Model-2's capacity to adapt to the complexities of detection in car environments.

Figure 4. shows the mAP @ IoU of 0.5:0.95 obtained for object detection for both lab and Car condition dataset. The training trajectory of Model-1 (working on lab data) starts at a mAP of 0.49588. As epochs progress, it steadily climbs to 0.99495 at IoU 0.5. Notably, the mAP values within the range of 0.5 to 0.95 illustrate a similar consistent trend, showcasing Model-1's stability across different localization thresholds.

In contrast, Model-2 (working with car driver data) starts with a mAP of 0.61716 and as the training epochs advance, it converges towards a mAP of 0.91667 at IoU 0.5. The mAP values across the IoU spectrum of 0.5 to 0.95 demonstrate Model-2's adaptability in achieving detection accuracies.

***F1-Confidence:*** At a confidence threshold of 0.416, our model achieves an F1 score of 0.95, indicating a high level of overall performance. This is crucial for achieving accurate object detection results.

***Precision-Confidence:*** Precision (P) represents the proportion of correct positive detections among all the positive predictions made by the model. The confidence threshold (Conf. Thresh.) is a parameter that determines the minimum confidence score required for a detection to be considered valid. In our case, with a confidence threshold of 0.968, our model achieves a perfect precision of 1.00, resulting in no false positives. This high precision demonstrates the model's ability to make highly confident and accurate detections, making it suitable for applications where false positives must be minimized.

***Precision-Recall:*** The model achieved an overall Precision of 0.984 mAP (mean Average Precision) at an IoU (Intersection over Union) threshold of 0.5. mAP is a measure of the model's accuracy in detecting objects with at least 50% overlap with the ground truth bounding boxes. A mAP of 0.984 indicates that our model has achieved a high level of accuracy in object detection, striking a good balance between Precision and Recall. This means the model is capable of both accurately identifying positive detections and capturing a significant proportion of the actual positive instances in the dataset.

***Recall-Confidence:*** In our model a recall of 1.00 at a confidence threshold of 0.00 is achieved which means that the model is detecting all positive instances, regardless of the confidence level. In other words, the model is not rejecting any detections based on their confidence scores, resulting in perfect recall. Achieving a recall of 1.00 at a confidence threshold of 0.00 indicates that the model captures all positive instances in the dataset, minimizing false negatives.

## *B. Head Pose and Eye Gaze Estimation results:*

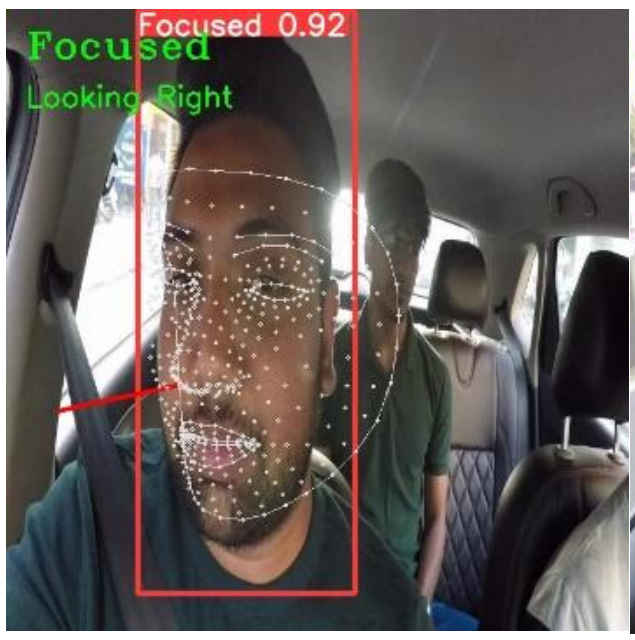

Fig. 5. Head-Pose Estimation

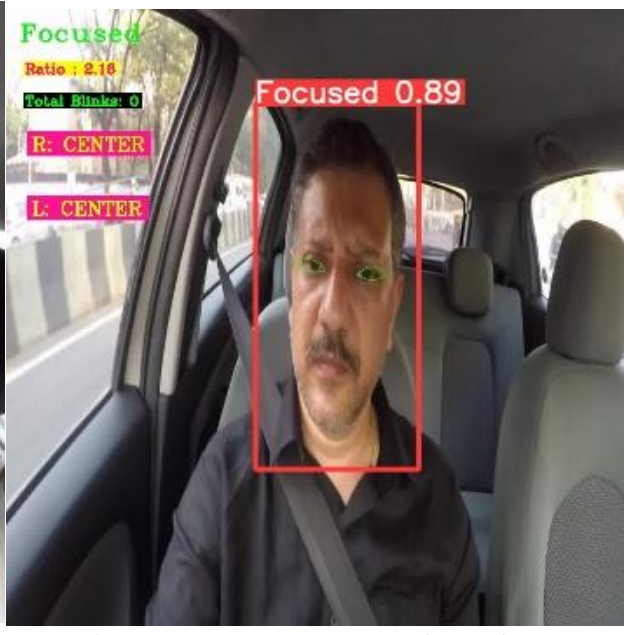

Fig. 6. Eye-Gaze Estimation

The above figures 5 and 6 shows the output obtained for head pose and eye gaze tracking in real time. The outputs obtained from eye gaze can be either Center or Left or Right which is estimated for both the eyes simultaneously using the algorithm that is explained in the methodology.

## *C. Evaluation metrics for the 5 different combinational frameworks:*

**For Lab Environment data:**

Figure 7. shows the evaluation metrics for different models for the dataset collected in lab. In lab conditions, the "FD" model achieves perfect precision, recall, and F1-score values of 1.0. This indicates that the model is able to accurately and comprehensively classify instances of interest without any errors. It demonstrates excellent performance in capturing positive instances and avoiding false positives or false negatives.

The "FD+HP" model maintains perfect precision while showing a slightly lower recall compared to the "FD" model. This suggests that while the model accurately identifies positive instances with high precision, it may miss a small fraction of relevant instances, possibly due to the introduction of head pose information. Similar to the "FD" model, the "FD+EG" model maintains perfect precision, recall, and F1-score values of 1.0. The inclusion of eye gaze information appears to enhance the model's ability to classify instances effectively even in lab conditions.

Both the "FD+HP+EG" model and “HP+EG” model exhibits lower precision, recall, and F1-score values compared to the previous models. This could indicate that the combination of features introduces complexities that result in decreased performance even in controlled lab conditions.

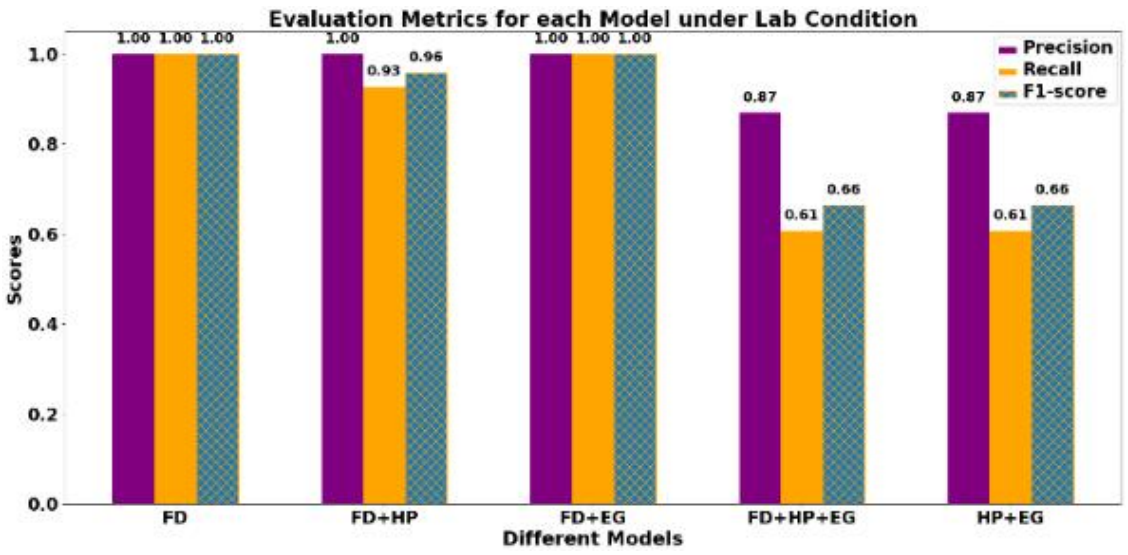

Fig. 7. Model Evaluation Metrics for Lab Condition Dataset

**For Car Environment:**

Figure 8. shows the evaluation metrics for different models for the dataset collected in car. The "FD" model, which relies solely on feature recognition, demonstrates high precision, recall, and F1-score values. In a sleep classification scenario, it's likely that feature recognition is effective at capturing key indicators of sleep-related behavior from individual frames. This indicates that the model can accurately identify patterns associated with sleep instances.

The "FD+EG" model, incorporating eye gaze (EG) along with feature recognition, maintains the same high precision, recall, and F1-score values. In the context of sleep classification, the inclusion of eye gaze information likely enhances the model's ability to accurately detect sleep-related instances. Eye gaze is known to be closely linked to sleepiness and can provide additional insights into a person's alertness level.

The "FD+HP" model, with the addition of head pose (HP) to feature recognition, achieves slightly lower recall while maintaining high precision and F1-score. In sleep classification, head pose information can contribute to identifying instances where the person's head posture indicates a sleep-related position. The slight reduction in recall might be due to the limitations of head pose features in certain sleep postures.

The "FD+HP+EG" model exhibits lower precision, recall, and F1-score values compared to the previous models. This might suggest that while the combination of features attempts to provide a comprehensive understanding of sleep-related behavior, it introduces complexities that affect overall performance. In real-time conditions, the challenges of accurately integrating head pose, eye gaze, and feature recognition might impact the model's performance.

The "HP+EG" model combines head pose (HP) and eye gaze (EG) features with the aim of improving sleep classification. However, the model's performance, as reflected in precision, recall, and F1-score values, falls short compared to the simpler "FD" and "FD+EG" models.

In the context of sleep classification, the inclusion of both head pose and eye gaze information introduces complexities that might impact the overall accuracy. While head pose can provide valuable insights into sleep-related positions, the challenges of accurately integrating both features could lead to compromised performance. The model's precision, recall, and F1-score values indicate that it struggles to maintain the same level of accuracy achieved by the "FD" and "FD+EG" models.

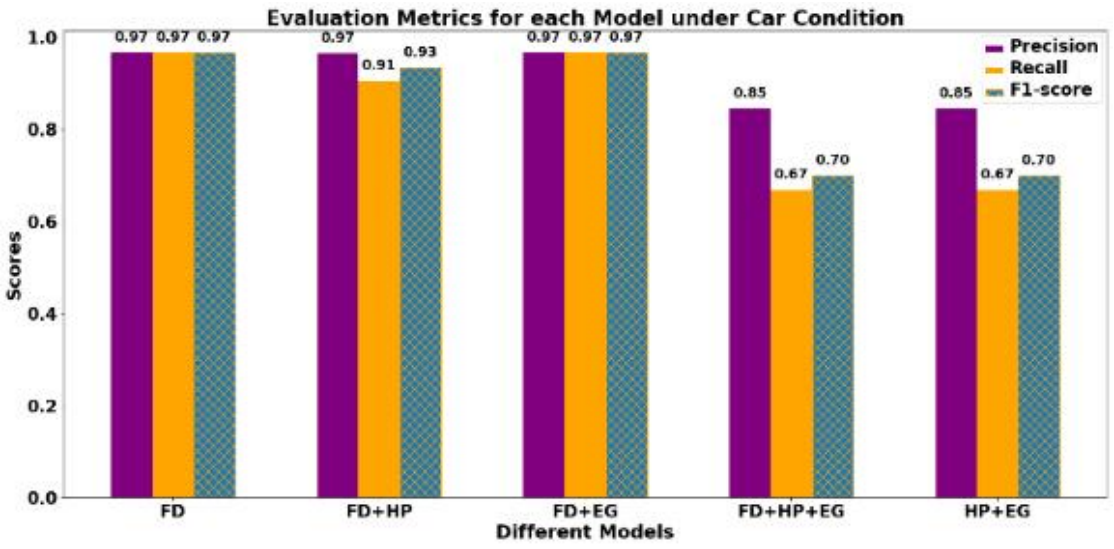

Fig. 8. Model Evaluation Metrics for Car Condition Dataset

## *D. Laboratory experimental results obtained for different modules in a controlled ambient lighting condition:*

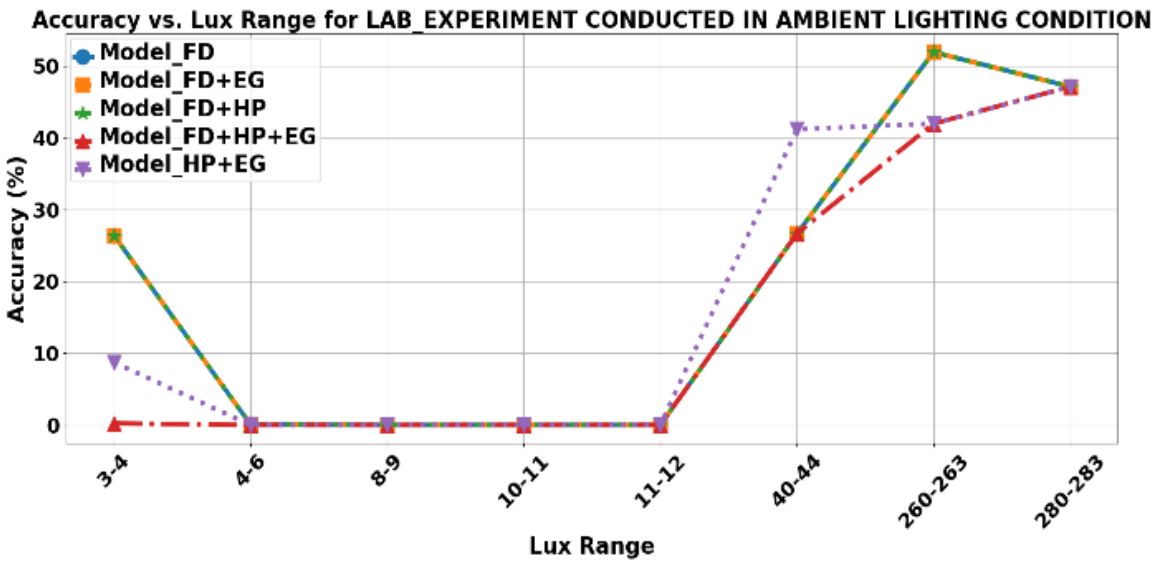

Fig. 9. Plot for variation of detection in accuracy vs the lux range for Lab level experiment

Figure. 9 represents the plot for accuracy vs the lux range for a lab experiment conducted in the varying ambient lighting condition. The models were able to detect the face and their feature with a varying range of accuracy from 0 to 30 percent when there was very less background light i.e., lux range of 3 to 4, whereas an accuracy of 0% can be seen for the lux range from 4 to 12. Even though the background light intensity is more when compared to the previous lighting condition, we observed the reason for the models to be not able to detect the faces in this range of lux values was found to be that the lighting condition was in such a way that the lights were just behind the person so a backlighting condition was observed to affect the model’s detection. But, as soon as the lights present in the sides were switched on, the light falling on the face from all the direction started to make the features of the face become more visible and clearer. Hence, we can see the rise in the accuracy for the range of lux values from 40 to 283. The experiment was conducted past 7pm and only the artificial lighting condition was present during the experiment. Hence, a lux value of range 3 to 283 is recorded.

## *E. Combined module results: Comparison between car condition and the lab condition for different combination of models:*

The different modules that have been analyzed are: [Feature/Face Detection (FD) + Head Pose (HP)]; [FD + Eye Gaze (EG)]; [HP + EG]; and [FD + HP + EG]. Table 2 presents the prediction results of test dataset obtained in percentage, for different modules combined together. For feature detection, we have trained two distinctive feature detection model in different environment - a lab environment for Model-1 and a car environment for Model-2. Model-1 was trained on a dataset captured in lab conditions, comprising approximately 99,909 images, while Model-2 was trained on a dataset collected in a car environment, consisting of about 114,000 images.

Test Set-1 contains the images from lab environment and the Test Set-2 contains the images collected in car environment. The Test Set-1 contains a total of 4995 images and the Test set-2 contains a total of 5781 images. Both the test sets have their actual ground truth available. The results obtained for different modules combined together is shown in Table 2.

$$\text{Accuracy} = \frac{\text{No.of Correct Predictions}}{\text{Count of Ground Truth}} * 100 \quad (4)$$

TABLE II. ACCURACY IN PERCENTAGE FOR DIFFERENT MODULES COMBINED TOGETHER FOR BOTH CAR AND LAB DATASET

| TEST DATASET | Data (number of images) | Feature Detection (FD) | FD + Head Pose Estimation (HP) | FD + Eye Gaze Tracking (EG) | HP + EG | FD + HP + EG |
| --- | --- | --- | --- | --- | --- | --- |
| **Test Set – 1 (Lab Environment)** | 4995 | 93.43 | 94.67 | 94.77 | 72.28 | 95.40 |
| **Test Set – 2 (Car Environment)** | 5781 | 89.64 | 90.91 | 94.45 | 76.27 | 93.67 |

## VI. CONCLUSION

This research demonstrates the potential of a multimodal system to enhance driver safety by integrating real-time feature detection, head pose estimation, and eye gaze tracking. The proposed approach leverages advanced computer vision techniques to monitor driver cognitive states, thereby offering a comprehensive understanding of driver behavior. By utilizing YOLOv5 for facial feature recognition and Mediapipe for head pose and eye gaze estimation, the system effectively detects driver states such as focus, distraction, and drowsiness in various lighting conditions.

Our methodology addresses key challenges in current driver monitoring systems, such as high false positive rates and limited contextual awareness. By incorporating additional data from a magnetometer and GPS, and integrating it with our approach would help in accurately distinguishing between intentional head movements and genuine distractions, enhancing the system's reliability. The results obtained from our methodology indicate significant improvements in detection accuracy during high lux conditions, achieving a mean average precision (mAP) of 98.4% for feature recognition and a real-time accuracy of approximately 93.67%, providing timely alerts and interventions to prevent accidents.

Furthermore, this work emphasizes the importance of robust data collection and model training, utilizing a dataset of 114,000 images collected from real-world driving scenarios. The evaluation conducted under different conditions highlights the system's adaptability and robustness.

## ACKNOWLEDGMENT

This work was supported by IITM-Stellantis consortia.